\documentclass{article}

\usepackage{microtype}
\usepackage{graphicx}
\usepackage{subcaption}
\usepackage{booktabs} 

\usepackage{hyperref}

\usepackage[preprint]{icml2027}

\usepackage{amsmath}
\usepackage{amssymb}
\usepackage{mathtools}
\usepackage{amsthm}

\usepackage[capitalize,noabbrev]{cleveref}

\theoremstyle{plain}
\newtheorem{theorem}{Theorem}[section]
\newtheorem{proposition}[theorem]{Proposition}
\newtheorem{lemma}[theorem]{Lemma}
\newtheorem{corollary}[theorem]{Corollary}
\theoremstyle{definition}

\newtheorem{assumption}[theorem]{Assumption}
\theoremstyle{remark}

\usepackage[textsize=tiny]{todonotes}
\newcommand{\V}{\mathcal{V}}
\newcommand{\W}{\mathcal{W}}
\newcommand{\E}{\mathbb{E}}
\newcommand{\KL}{\mathrm{KL}}
\newcommand{\cbal}{c_{\mathrm{bal}}}
\newcommand{\Cbal}{C_{\mathrm{bal}}}
\newcommand{\csep}{c_{\mathrm{sep}}}

\icmltitlerunning{Perception First or Language First?}

\begin{document}
	
	\twocolumn[
	\icmltitle{Perception First or Language First? \\
		A Sample-Complexity Theory of Visually Grounded Language Learning}

	\icmlsetsymbol{equal}{*}
	
	\begin{icmlauthorlist}
		\icmlauthor{Xin Zhang}{ttu}
		\icmlauthor{Victor S. Sheng}{ttu}
	\end{icmlauthorlist}
	
	\icmlaffiliation{ttu}{Department of Computer Science, Texas Tech University, Lubbock, Texas, USA}
	
	\icmlcorrespondingauthor{Xin Zhang}{xin.zhang@ttu.edu}

	\icmlkeywords{grounded language learning, sample complexity, multimodal learning, random hierarchy model}
	
	\vskip 0.3in
	]

	\printAffiliationsAndNotice{}  
	
	\begin{abstract}
		Abstract tasks that humans learn after starting school are often handled well by large multimodal models, yet these models frequently misunderstand things children grasp before age two, such as the fact that obscured objects do not disappear. This is a modern version of Moravec's paradox. Interestingly, the learning paths of humans and many such models are also exactly opposite. Children first learn to see from images alone and then spend the preschool years on grounding by matching heard words with seen objects. Many large models, on the other hand, connect language models that have read vast amounts of text to vision encoders that learn to see through image-text pairs. So, is learning to see through grounding sufficient to generate this paradox? We answer this with a simplified model where scenes are composed of nested components, captions name only one level of components, and text describes how these components are combined. Learners who first learn to see from images alone need only a few image-text pairs to learn each word. Learners who learn to see through grounding require a number of image-text pairs that increases exponentially with the number of levels between pixels and words, a number that cannot be reduced by reading more text. For abstract concepts, text actually saves exactly this exponential factor compared to pixels. Experiments on synthetic data matched the predictions. On real images, the number of image-text pairs required to name an object varied about tenfold depending on the pretrained vision encoder, with the fewest always required by learners who had never read text before.
	\end{abstract}
	
	\section{Introduction}
	\label{sec-intro}
	
	Children spend years looking, grasping, and exploring before their first word, and several more years before their first page. By the time they learn to speak, they already tell apart the things around them. Words are an added layer. Written language arrives last, and children's understanding of the unseen largely relies on it. Large language models take the opposite approach. They read first, in unparalleled volume \citep{frank2023bridging}, with images often added later through captions \citep{radford2021clip,liu2023llava}.
	
	These two paths lead to different results. Language models excel at abstract concepts but err on things obvious to young children. This flaw in machines was noticed long ago \citep{moravec1988mind}, and careful measurements now provide evidence. Multimodal models are scaling up, showing strong progress in high-level tasks but little in the early, low-level abilities children develop \citep{li2025core}. Text-trained models learn the sensory-independent features of human concepts but miss the sensory-dependent ones \citep{xu2025grounding}. Children learn concrete words early, but this advantage does not hold in language models \citep{chang2022word,ficarra2025distributional}. Are these phenomena accidents of engineering or due to the order of learning? To our knowledge, no theory has compared these two orders.
	
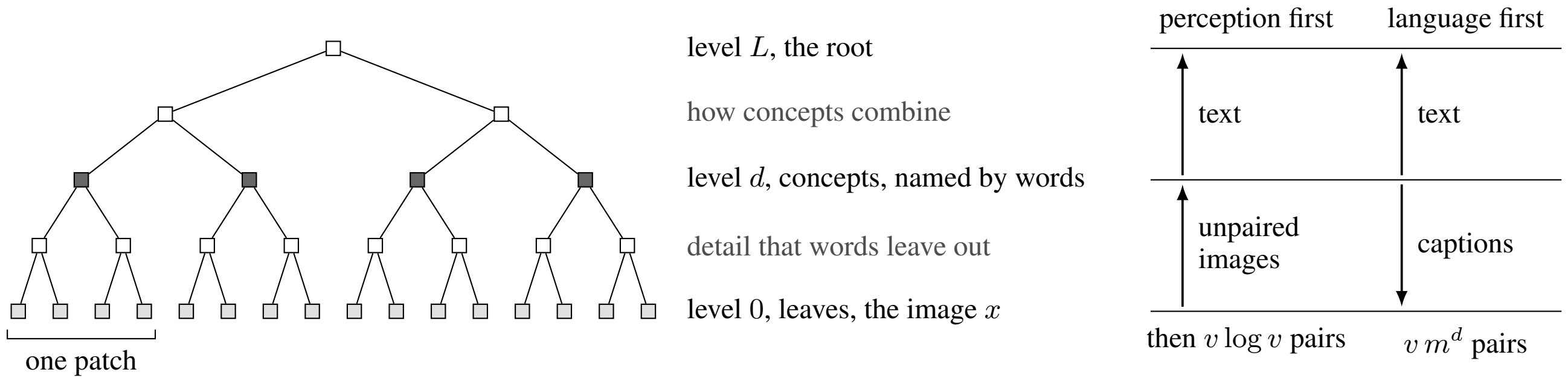
\begin{figure*}[t]
		\centering
		\begin{tikzpicture}[x=1cm,y=1cm,font=\footnotesize,
			sym/.style={draw,rectangle,minimum size=4.4pt,inner sep=0pt},
			con/.style={sym,fill=black!60},
			leaf/.style={sym,fill=black!12},
			arr/.style={-latex,line width=0.7pt}]
			\foreach \i in {0,...,15} \node[leaf] (a\i) at (0.46*\i,0) {};
			\foreach \i in {0,...,7}  \node[sym]  (b\i) at (0.92*\i+0.23,0.72) {};
			\foreach \i in {0,...,3}  \node[con]  (c\i) at (1.84*\i+0.69,1.44) {};
			\foreach \i in {0,1}      \node[sym]  (d\i) at (3.68*\i+1.61,2.16) {};
			\node[sym] (e0) at (3.45,2.88) {};
			\foreach \i in {0,...,7} {
				\pgfmathtruncatemacro\l{2*\i}
				\pgfmathtruncatemacro\r{2*\i+1}
				\draw (b\i) -- (a\l);
				\draw (b\i) -- (a\r);
			}
			\foreach \i in {0,...,3} {
				\pgfmathtruncatemacro\l{2*\i}
				\pgfmathtruncatemacro\r{2*\i+1}
				\draw (c\i) -- (b\l);
				\draw (c\i) -- (b\r);
			}
			\foreach \i in {0,1} {
				\pgfmathtruncatemacro\l{2*\i}
				\pgfmathtruncatemacro\r{2*\i+1}
				\draw (d\i) -- (c\l);
				\draw (d\i) -- (c\r);
			}
			\draw (e0) -- (d0);
			\draw (e0) -- (d1);
			\draw[line width=0.4pt] (-0.12,-0.2) -- (-0.12,-0.3) -- (1.5,-0.3) -- (1.5,-0.2);
			\node[anchor=north] at (0.69,-0.3) {one patch};
			\node[anchor=west] at (7.2,2.88) {level $L$, the root};
			\node[anchor=west] at (7.2,1.44) {level $d$, concepts, named by words};
			\node[anchor=west] at (7.2,0) {level $0$, leaves, the image $x$};
			\node[anchor=west,text=black!70] at (7.2,2.16) {how concepts combine};
			\node[anchor=west,text=black!70] at (7.2,0.72) {detail that words leave out};
			\draw[line width=0.4pt] (12.4,0) -- (16.9,0);
			\draw[line width=0.4pt] (12.4,1.44) -- (16.9,1.44);
			\draw[line width=0.4pt] (12.4,2.88) -- (16.9,2.88);
			\draw[arr] (12.75,0.05) -- (12.75,1.39);
			\draw[arr] (12.75,1.49) -- (12.75,2.83);
			\node[anchor=west,align=left] at (12.8,0.72) {unpaired\\images};
			\node[anchor=west] at (12.8,2.16) {text};
			\node[anchor=south] at (13.45,2.92) {perception first};
			\draw[arr] (15.15,1.39) -- (15.15,0.05);
			\draw[arr] (15.15,1.49) -- (15.15,2.83);
			\node[anchor=west] at (15.2,0.72) {captions};
			\node[anchor=west] at (15.2,2.16) {text};
			\node[anchor=south] at (15.85,2.92) {language first};
			\node[anchor=north] at (13.45,-0.05) {then $v\log v$ pairs};
			\node[anchor=north] at (15.85,-0.05) {$v\,m^{d}$ pairs};
		\end{tikzpicture}
		\caption{The model and the two routes. Left, a scene with $L=4$ levels, branching factor $s=2$ and words at level $d=2$. Perception receives the leaves and a caption names the four concepts. Right, which data teaches which levels on each route. The perception-first learner crosses the gap between leaves and words with unpaired images and then needs about $v\log v$ pairs to attach the words. The language-first learner crosses the same gap with captions as labels and needs about $v\,m^{d}$ pairs, where $m$ is the number of equivalent realizations of a part.}
		\label{fig-model}
	\end{figure*}

	This paper gives such a theory. We compare the two orders in a data model, where the comparison can be made exactly. Each scene is generated from a tree (\cref{fig-model}). The leaves represent what is perceived. Each inner node is a component made of smaller components, and the same component can have several equivalent combinations. Language names the components at one level of the tree. A caption names each component of a scene at that level, while text is a set of captions without images. The levels below the names contain details not stated by the words. The levels above contain how the named components combine. This is shown in both images and text. Learners can use images alone, text alone, or captioned images. If the levels below the names are learned only from images, we call the learner \emph{perception first}. If they are learned from captions, we call it \emph{language first}.
	
	We obtain four results.
	
	\textbf{Naming is cheap.} If perception already distinguishes what a word refers to, then however many levels are below the names, the number of captioned samples needed to match the words is proportional to the vocabulary size (up to a logarithmic factor). If a scene contains several components at once, the patterns shared by images and text can completely replace the captions. We give the exact condition.
	
	\textbf{Using captions as teachers is expensive.} If learners rely on captions to organize their perception, the number of captioned samples needed grows exponentially with the number of levels between pixels and words. Each time perception organizes a level, this number decreases by a fixed factor, giving an exchange rate between images without and with captions.
	
	\textbf{Reading more text does not reduce this overhead.} Given captioned samples, no amount of text provides any information about the levels below the names. This conclusion is exact and holds for all learners.
	
	\textbf{For abstract concepts, text is a shortcut.} Moving from words to the abstract levels, compared to moving from pixels, skips precisely the levels between pixels and words. For learners that predict their input, learning an abstract level from text is cheaper than from pixels. The saving factor is exactly the exponential factor that captions cost.
	
	The picture is symmetrical. Learners on the pixel side feel abstract concepts are far away, but language can bring them closer. Learners at the word level perceive pixels as distant, while the text they read offers nothing to bring them closer. The reason for these scenarios is the same. The learning signal weakens by a fixed factor with each level of distance from the target. Pixels represent perceptual signals, while words represent linguistic signals. Each can teach what is close with little data.
	
	The first and third results hold for any learner. The second result is proved for learners who observe which words a perceptual pattern appears with, grouping patterns accordingly—the signal a caption loss provides. We also give an upper bound on what this signal can reveal, matching the second result. The fourth result is derived by exactly reducing the problem and applying known laws of token predictors.
	
	We test these conclusions with six experiments (\cref{sec-experiments}). Five use data from the model, testing convolutional networks, transformers, and two explicit algorithms. The measured cost of convolutional networks matches the predictions, while that of transformers grows faster with the number of levels. The sixth connects pretrained vision encoders to language models saved at different training stages. The number of captioned images needed to teach a model to name an object varies about tenfold with the vision encoder, and in every case, the learner needing the fewest has read no text.
	
	\section{Related Work}
	\label{sec-related}
	
	\textbf{Hierarchical models of data.} Trees of latent variables have long been used to characterize the structure of data exploited by deep networks \citep{mossel2016deep}. \citet{cagnetta2024rhm} proposed the random hierarchy model and showed that the number of labeled samples required for a deep network to learn it is polynomial in the input size, with the exponent set by the number of equivalent realizations. \citet{ren2026provable} proved a matching upper bound for gradient descent. \citet{cagnetta2024language}, \citet{favero2025compositional}, and \citet{cagnetta2025scaling} analyzed learners predicting their own tokens. \citet{korchinski2026latents} compared supervision, token prediction, and latent prediction, and proved that the number of samples required for latent prediction does not increase with depth. \citet{hong2023granularity} investigated how the placement of labels within a hierarchy affects what the network learns. These works only consider one view of the data, with labels at the root. In this model, no one has analyzed supervision from an intermediate level, which is what words provide. Our second view, placed at such a level, makes learning order a question that can be posed.
	
	\textbf{Theory of multimodal learning.} Several works explain why two modalities beat one \citep{huang2021multimodal,lu2023theory,karchmer2024separations}, and what contrastive training can identify \citep{daunhawer2023identifiability}. \citet{oko2025statistical} model images and text as two trees sharing a root, investigating what contrastive training on image-text pairs learns. The Platonic representation hypothesis posits that models across modalities converge to the same representation \citep{huh2024platonic}. \citet{balestriero2026platonic} proved a version of this hypothesis. None of these works counts the image-text pairs required for each training order.
	
	\textbf{Training order in practice.} Two common approaches connect language models to vision. One trains an encoder through a frozen language model \citep{tsimpoukelli2021frozen}. The other adds a small mapping to a pretrained encoder \citep{merullo2023linearly,liu2023llava}. Some works have compared these approaches to training all modalities from the beginning \citep{shukor2025scaling,han2026physics}. Encoders trained without language can match those trained on captions \citep{fan2025scaling}. Alignment without paired data has been studied between two languages \citep{conneau2018word}, and between images and text \citep{schnaus2025blind}. While theories of curriculum learning concern the order of samples within one task \citep{saglietti2022curriculum}, we are concerned with the order of modalities.
	
	\textbf{Symbol grounding and child development.} The question of how symbols acquire meaning goes back to \citet{harnad1990symbol}. Children's earliest words refer to concrete things. Abstract words are learned later through language itself \citep{gleitman2005hard}. \citet{lake2023word} and \citet{zhuang2024visual} compared word meaning and word learning in humans and models.
	\section{Setup}
	\label{sec-setup}
	
	\subsection{A Hierarchy Seen from Two Sides}
	
	We adopt the random hierarchy model of \citet{cagnetta2024rhm}. It has a depth of $L$, a branching factor of $s$, a vocabulary size of $v$, and $m$ production rules for each symbol, satisfying $mv\le v^s$. Each level $\ell$ from $0$ to $L$ has an alphabet $\V_\ell$ consisting of $v$ symbols. When $\ell\ge 1$, each symbol $a\in\V_\ell$ has $m$ tuples in $\V_{\ell-1}^s$, forming a set $R_\ell(a)$, its production rules. No tuple can belong to two symbols. A tuple belonging to a symbol is \emph{grammatical}, and this symbol is its \emph{parent}. Two tuples with the same parent are \emph{synonyms}. Each level has $mv$ grammatical tuples, which are uniformly drawn without replacement from all $v^s$ possible tuples and then randomly assigned to the symbols. Different levels are independent.
	
	A scene is generated from the top level. The root node is uniformly distributed over $\V_L$. Each symbol independently and uniformly selects one of its $m$ tuples, and the $s$ symbols in this tuple become its child nodes. The $s^L$ leaf nodes form the image $x$. Since no tuple has two parents, each symbol at each level is uniquely determined by $x$. We denote the string of $s^{L-\ell}$ symbols at level $\ell$ as $x^{(\ell)}$, so $x^{(0)}=x$.
	
	Language enters at level $d$, with $1\le d\le L$. We call the symbols in $\V_d$ \emph{concepts}, and the $s^d$ leaf nodes under a concept a \emph{patch}. A scene has $K=s^{L-d}$ patches. A \emph{lexicon} is a one-to-one correspondence $\pi$ from $\V_d$ to a set $\W$ containing $v$ words. It is drawn uniformly and independently of the production rules. The caption $y$ for $x$ lists the words of its patches in order, so $y_i=\pi(x^{(d)}_i)$ for $i$ from $1$ to $K$. A \emph{sentence} is a caption without its scene.
	
	For example, when $s=2$ and $d=2$, a patch has four leaf nodes. A concept has $m$ pairs of intermediate-level symbols, where each intermediate-level symbol has $m$ pairs of leaf nodes, so a concept has $m^{3}$ possible forms, all corresponding to the same word. The number $m$ measures how much a component can change without altering what it is.
	
	The rules $R_1,\dots,R_d$ describe how a concept becomes leaf nodes. Captions do not specify which synonymous realization is used, so these levels contain details omitted by the words. The rules $R_{d+1},\dots,R_L$ describe how concepts are combined, shaping images and text alike.
	
	\subsection{Data, Signals, and Routes}
	
	Learners receive unpaired images, sentences, and captioned scenes $(x,y)$, which we call \emph{pairs}. We count these three types of data separately because they differ in cost. Sensory data is free for embodied learners, text is abundant, but pairs are scarce.
	
	Learning level $\ell$ means identifying which tuples in level $\ell-1$ are synonyms, up to a renaming of the symbols in level $\ell$. Three types of signals drive this learning. Learners can predict their input based on context, predicting either tokens or their own latent variables. They can also predict labels at a higher level. Masked and next-token objectives belong to the first category, data2vec \citep{baevski2022data2vec} belongs to the second, and the caption objective of CLIP \citep{radford2021clip} belongs to the third, where the labels are words.
	
	A \emph{route} specifies which signals teach which levels (\cref{fig-model}). In the perception-first route, unpaired images teach levels $1$ to $d$, pairs attach the words, and text teaches the levels above $d$. In the language-first route, text teaches the levels above $d$, and the words in pairs teach levels $1$ to $d$. The former is an idealized child. The latter is an idealized language model whose vision encoder is trained on captions. In a mixed route, unpaired images teach levels $1$ to $j$ and captions teach levels $j+1$ to $d$.
	
	\Cref{tab-laws} lists the known conclusions when the data has only one view. The first law is derived from a signal-to-noise argument by \citet{cagnetta2024rhm} and verified on convolutional networks. The matching upper bound is proven by \citet{ren2026provable}. The second law summarizes results on next-token, masked, and denoising objectives \citep{cagnetta2024language,favero2025compositional,korchinski2026latents}. The third law is proven by \citet{korchinski2026latents} for a clustering algorithm and observed on data2vec \citep{baevski2022data2vec}. Constants and logarithms are omitted.
	
	\begin{table}[t]
		\caption{Known laws for a hierarchy with one view. The number of samples is the one at which the stated levels are learned from the leaves.}
		\label{tab-laws}
		\begin{center}
			\begin{small}
				\begin{tabular}{lll}
					\toprule
					Signal & Samples & What is learned \\
					\midrule
					Label $h$ levels above the leaves & $v\,m^{h}$ & all $h$ levels \\
					Tokens & $v\,m^{\ell+2}$ & level $\ell\ge 1$ \\
					Latent prediction & $v\,m^{3}$ & every level \\
					\bottomrule
				\end{tabular}
			\end{small}
		\end{center}
		\vskip -0.1in
	\end{table}
	
	\section{Theory}
	\label{sec-results}
	
	\subsection{How Far a Signal Carries}
	
	All results rest on the same fact. The identity of a symbol decays geometrically along the tree.
	
	\begin{lemma}[Signal decay]
		\label{lem-decay}
		Fix a node at level $t+h$ and one of its descendants at level $t$, with $h\ge 1$. Let $Q(a\mid b)$ be the probability that the descendant carries the symbol $a$ given that the node carries $b$. For rules drawn as in \cref{sec-setup} and any two symbols $b\ne b'$,
		\begin{equation*}
			\E\,\bigl\|Q(\cdot\mid b)-Q(\cdot\mid b')\bigr\|_2^2 \;=\; 2\lambda^{h},
			\qquad \lambda=\frac{1-1/v}{m\,(1-v^{-s})} .
		\end{equation*}
		If the descendant is drawn uniformly among the $s^h$ descendants at level $t$, the same holds with $\lambda/s$ in place of $\lambda$.
	\end{lemma}
	
	The proof goes level by level (\cref{app-decay}). Let $T$ be the transition probability matrix of one level on the path, and $u$ the difference between two distributions over symbols. Then $\E\|uT\|_2^2=\lambda\|u\|_2^2$ holds exactly, and the levels are independent. This lemma is an identity that sharpens the variance estimates of \citet{cagnetta2024rhm} and \citet{ren2026provable}. Since $\lambda$ is close to $1/m$, a signal $h$ levels away from a rule carries a trace of that rule whose square is of order $m^{-h}$, and the number of samples required to detect such a trace grows as its inverse. The laws in \cref{tab-laws} are special cases of this. A label $h$ levels above a leaf node costs $m^{h}$. A leaf token $\ell$ levels below a rule costs $m^{\ell}$. A latent target at the level of the rule costs a constant. The difference between perception and language lies in where their signals sit. The rest of this section derives the consequences.

	\subsection{Naming Is Cheap}
	
	Assume perception has done its job. The learner has a mapping that maps each patch to its concept, up to a renaming $\sigma$ of the concepts. This mapping could come from, for example, latent prediction on unpaired images. Now it sees $n$ pairs and must learn the lexicon. \emph{Matching} names each concept using the word that accompanies it. Let $p_a$ be the probability that a patch uniformly drawn from a scene displays concept $a$, and $r_a$ the probability that $a$ appears in a scene. After $n$ pairs, let $\Gamma_n$ be the sum of $p_a$ for the unseen concepts, and $U_n$ their number. A fresh patch is a patch drawn uniformly from a new scene and displayed individually.

	\begin{theorem}[Naming]
		\label{thm-naming}
		(i) Matching misnames a fresh patch with probability at most
		$\E\,\Gamma_n=\sum_a p_a(1-r_a)^n\le \exp(-n\,r_{\min})$, where $r_{\min}$ is the smallest $r_a$ among the concepts with $p_a>0$.
		(ii) Every learner that receives the same $n$ pairs and no further text misnames a fresh patch with probability at least $\E\bigl[\Gamma_n(1-1/U_n)\bigr]\ge \E\,\Gamma_n-\max_a p_a$. This holds whatever the learner knows about the rules.
	\end{theorem}
	
	The upper bound counts the unseen concepts. The lower bound relies on a symmetry. Given these pairs, there is a uniformly random one-to-one correspondence between unseen concepts and unused words, so the learner can at best guess among them.
	
	Therefore, matching is optimal up to an additive term $\max_a p_a$, which is about $1/v$. A scene with $K$ patches names at most $K$ concepts at once, and when concepts appear equally often, $r_a$ is about $K/v$. To keep misnamed patches to a fraction $\epsilon$, about $(v/K)\log(1/\epsilon)$ pairs are needed. To name each concept, about $(v/K)\log v$ pairs are needed. Neither $m$ nor $d$ appears here. The depth of perception has been paid for with unpaired images. The cost is $v\,m^{3}$ with latent prediction and $v\,m^{d+2}$ with token prediction (\cref{tab-laws}).
	
	When the scene has structure, naming does not even require pairs.

	\begin{proposition}[Naming without pairs]
		\label{prop-nopairs}
		Let the learner know the law of the concept string $x^{(d)}$ up to a renaming of the concepts, from unpaired images, and the law of sentences, from text. The lexicons consistent with both are exactly the maps $\pi\circ g$, where $g$ is a permutation of $\V_d$ that leaves the law of $x^{(d)}$ unchanged. The lexicon is thus determined without any pair if and only if the identity is the only such permutation. This is the case, for instance, when no two concepts have the same frequency.
	\end{proposition}
	
	Naming is then deciphering a substitution cipher, which is precisely aligning the two modalities in this model using a common structure \citep{conneau2018word,huh2024platonic,schnaus2025blind}. When each scene displays only one uniformly drawn concept, any permutation satisfies the condition, unpaired data says nothing about the lexicon, and \cref{thm-naming} gives the cost.

	\subsection{Captions Are a Costly Teacher}
	
	Now suppose perception has been learned up to level $j<d$. The learner can write each patch as a string of $s^{d-j}$ symbols at level $j$, up to a renaming of the symbols. When $j=0$, this is the original patch. The remaining levels must be learned from words.
	
	For a symbol $a$ at level $t$ ($j<t\le d$), its \emph{word profile} $\omega_a$ is the word distribution of the patch given that the first symbol at level $t$ is $a$. Synonymous tuples share the same parent and therefore the same word profile, since the production rule chosen for a symbol is independent of everything above it. The \emph{co-occurrence learner} in \cref{alg-cooc} utilizes this. It takes the first patch of each pair and climbs one level at a time. If a tuple consists of the first $s$ symbols of the patch at the current level, it is said to \emph{open} the patch. When $t < d$, the threshold is $\theta_t = \tfrac12\csep\lambda^{(d-t)/2}$, and when $t = d$, it is $\theta_d = \tfrac12$. At level $d$, each group represents a word.
	
	\begin{algorithm}[tb]
		\caption{Co-occurrence learner}
		\label{alg-cooc}
		\begin{algorithmic}
			\STATE {\bfseries Input} $n$ patches written at level $j$, with their words
			\FOR{$t=j+1$ {\bfseries to} $d$}
			\STATE For every tuple $\tau$ of level $t-1$ that opens a patch, record the empirical law $\hat\omega_\tau$ of the word of the patch.
			\STATE Merge $\tau$ and $\tau'$ when $\|\hat\omega_\tau-\hat\omega_{\tau'}\|_2\le\theta_t$.
			\STATE Rewrite every patch at level $t$, with one symbol per merged group.
			\ENDFOR
			\STATE {\bfseries Output} for each patch, the word of its group at level $d$
		\end{algorithmic}
	\end{algorithm}
	
	\begin{assumption}[Regular grammar]
		\label{ass-regular}
		There are constants $0<\cbal\le 1\le\Cbal$ and $0<\csep\le 1$ such that, for every level $t$ with $j<t\le d$, (a) every grammatical tuple of level $t-1$ opens a patch with probability between $\cbal/(vm)$ and $\Cbal/(vm)$, and (b) if $t<d$, any two distinct symbols $a,a'$ of level $t$ satisfy $\|\omega_a-\omega_{a'}\|_2\ge\csep\,\lambda^{(d-t)/2}$.
	\end{assumption}
	
	Part (b) asks for the separation that \cref{lem-decay} gives on average (\cref{app-decay}). Assumptions of this kind underlie the single-view theorems of \citet{ren2026provable} and \citet{korchinski2026latents}, and Experiment 1 measures how often they hold for random rules.
	
	\begin{theorem}[Captions as the teacher]
		\label{thm-captions}
		Let $0\le j<d$ and suppose the learner knows every patch at level $j$ up to a renaming.
		
		(i) The level-$j$ string of a patch and its word are distributed as the input and the label of a hierarchy with the $d-j$ levels of rules $R_{j+1},\dots,R_d$. Learning to name patches from $n$ pairs is supervised learning of this hierarchy.
		
		(ii) Under \cref{ass-regular}, the co-occurrence learner names every patch correctly with probability at least $1-\delta$ as soon as
		\begin{equation*}
			n\;\ge\;\frac{100\,v\,m}{\cbal\,\csep^{2}\,\lambda^{d-j-1}}\Bigl(1+\log\frac{2vm(d-j)}{\delta}\Bigr).
		\end{equation*}
		
		(iii) Let $\tau,\tau'$ be tuples of level $j$ with different parents $a\ne a'$, and suppose $\tau'$ opens a patch with probability at most $\Cbal/(vm)$. If $n\le vm/(2\Cbal\,\KL(\omega_a\|\omega_{a'}))$, then no rule that decides from the words seen with $\tau$ and with $\tau'$ whether the two tuples are synonyms is reliable. Its probability of error under the true rules and its probability of error when $\tau'$ is made a synonym of $\tau$ sum to at least $1/2$.
	\end{theorem}
	
	Since $\lambda^{-1}$ is close to $m$, part (ii) states that, up to a log factor, $v\,m^{d-j}$ pairs suffice. Part (iii) is its converse, addressing the signal provided by captions. If the probability of each word under $\omega_{a'}$ is at least $c/v$, then $\KL(\omega_a\|\omega_{a'})\le (v/c)\|\omega_a-\omega_{a'}\|_2^2$, and by \cref{lem-decay}, the right-hand side is of order $v\lambda^{d-j-1}$, so below about $m^{d-j}$ pairs, the words accompanying two tuples do not indicate whether they are synonyms. The two bounds have the same dependence on depth, differing by a factor of order $v\log v$. By part (i), the first law of \cref{tab-laws} applies, so convolutional networks require $v\,m^{d-j}$ pairs.
	
	The proofs are all counts. A tuple opens a patch in about $n/(vm)$ pairs. A word profile estimated with $N$ observations differs from the truth by about $N^{-1/2}$, while the profiles to be distinguished at the lowest level differ by about $\lambda^{(d-j-1)/2}$. The learner looks at the first tuple of each patch. If a tuple is counted wherever it appears in a patch, each level between the tuple and the word multiplies its observation count by $s$, and by the second part of \cref{lem-decay}, the squared distance between profiles is divided by the same factor. The number of pairs is unchanged, as \citet{cagnetta2024rhm} observed for weight sharing.
	
	This theorem is an exchange rate. The number of pairs is divided by about $m$ for each level learned by perception alone. When $j=d$, there is nothing left to learn from captions, and \cref{thm-naming} takes over. When $j=0$, the learner pays the full $v\,m^{d}$. In practice, $j$ is an attribute of the encoder. An encoder trained on unpaired images, if its features distinguish symbols at level $j$, gives each patch at level $j$ to the learner, and the theorem calculates how many pairs are needed for the remaining levels.
	
	To see how much is involved, take $v=32$, $m=8$, and $d=4$. Naming requires about $v\log v\approx110$ patch-word pairs. Using captions as teachers requires about $v\,m^{4}\approx1.3\times10^{5}$. For perception from unpaired images, latent prediction requires about $v\,m^{3}\approx1.6\times10^{4}$ images, while token prediction requires about $v\,m^{6}\approx8\times10^{6}$.
	
	\subsection{Text Does Not Lower the Cost}
	
	A language-first learner has read a great deal before it sees its first pair. One might expect this knowledge to make perception easier to learn. It does not.
	
	\begin{theorem}[Text and grounding]
		\label{thm-text}
		Name the concepts by their words, so that $R_1,\dots,R_d$ describe how words turn into leaves. Let $\mathcal{D}$ be $n$ pairs and $\mathcal{Y}$ any number of sentences. Conditionally on $\mathcal{D}$, the rules $R_1,\dots,R_d$ are independent of $\mathcal{Y}$ and of the rules above level $d$. So, for every loss that depends on the learner's output and on $R_1,\dots,R_d$ only, the smallest expected loss that can be reached from $\mathcal{D}$ and $\mathcal{Y}$ equals the smallest that can be reached from $\mathcal{D}$ alone. This covers the probability of misnaming a patch that is shown alone and whose word is drawn from a fixed law.
	\end{theorem}
	
	The theorem holds for every learner, however much it has read and however it computes. Its proof is a factorization. Captions depend only on the rules above the words, and an image given its caption depends only on the rules below them, so the pairs lead to the same posterior over the lower rules with and without text.
	
	Text is still useful to a language-first learner in one way. Knowing how words combine lets it guess the word of a patch from the words of its neighbors.
	
	\begin{proposition}[Guessing from context]
		\label{prop-context}
		Let $L>d$ and suppose the learner knows $R_{d+1}$ in terms of words. Take a patch and the $s-1$ other patches below the same node of level $d+1$. Given only the words of these other patches, the learner can name the patch with probability at least $1/(1+m\,v^{2-s})$ on average over the rules.
	\end{proposition}
	
	For $s=2$ this is one in $m+1$, and for $s\ge3$ it is close to one when $m$ is small next to $v^{s-2}$, against about one in $v$ without text. The guess needs the words of the neighbors. It serves a learner that can already name most of what it sees, and it lets such a learner name a thing that it has never seen with its word. Such a guess comes from the sentence and not from the patch, and a patch shown alone gets no help. Combined with \cref{prop-nopairs}, \cref{thm-text} draws a line. Text can stand in for pairs when it comes to naming, which is the cheap part, and only for a learner that can already see. It cannot stand in for pairs in teaching perception.
	
	\subsection{Text Is a Shortcut to Abstraction}
	
	What text does buy is abstraction.
	
	\begin{proposition}[Text and abstraction]
		\label{prop-shortcut}
		Sentences are distributed as the leaves of a hierarchy with the $L-d$ levels of rules $R_{d+1},\dots,R_L$ over the alphabet $\W$. For every learner and every $\ell>d$, learning level $\ell$ from text is the problem of learning level $\ell-d$ of that hierarchy from its leaves.
	\end{proposition}
	
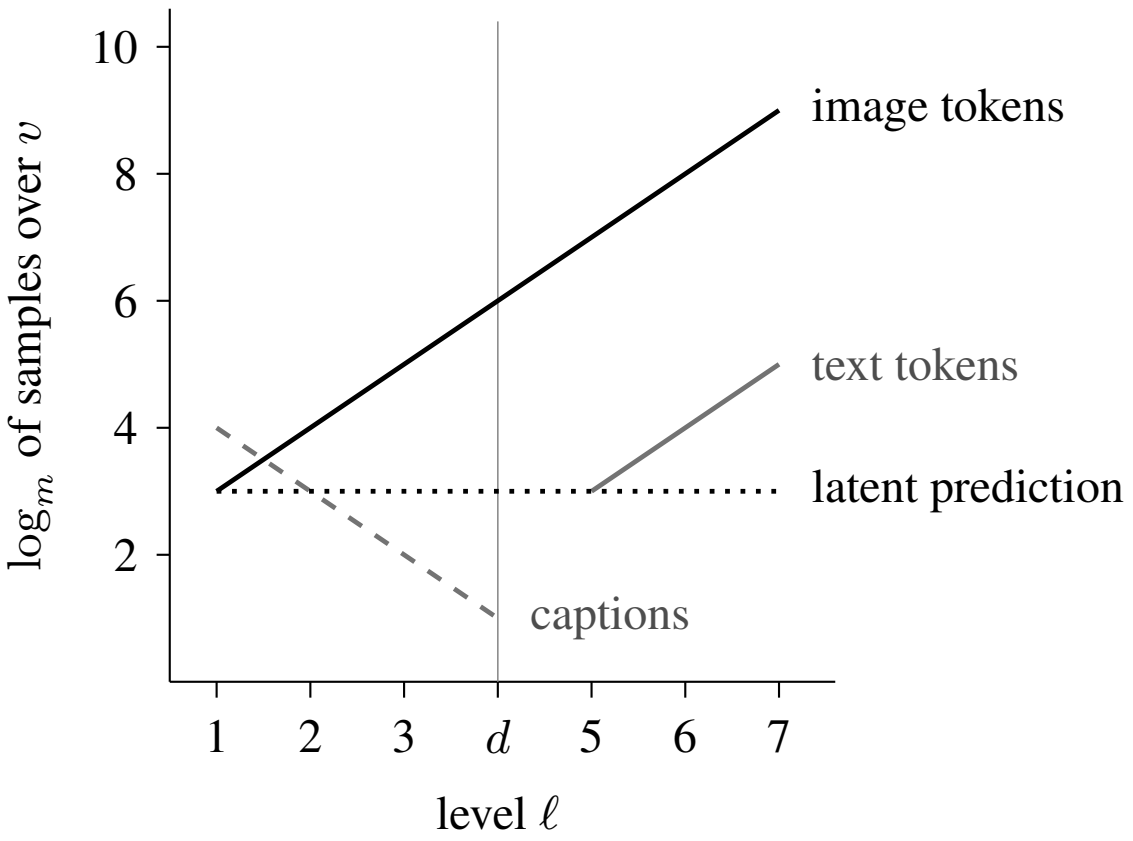
\begin{figure}[t]
		\centering
		\begin{tikzpicture}[x=0.62cm,y=0.42cm,font=\footnotesize]
			\draw[line width=0.4pt] (0.5,0) -- (7.6,0);
			\draw[line width=0.4pt] (0.5,0) -- (0.5,10.6);
			\foreach \x in {1,...,7} \draw (\x,0) -- (\x,-0.25);
			\foreach \x in {1,2,3,5,6,7} \node[anchor=north] at (\x,-0.3) {\x};
			\node[anchor=north] at (4,-0.3) {$d$};
			\foreach \y in {2,4,6,8,10} { \draw (0.5,\y) -- (0.36,\y); \node[anchor=east] at (0.36,\y) {\y}; }
			\node[anchor=north] at (4.0,-1.5) {level $\ell$};
			\node[rotate=90,anchor=south] at (-0.55,5.3) {$\log_m$ of samples over $v$};
			\draw[line width=0.3pt,black!45] (4,0) -- (4,10.4);
			\draw[line width=0.9pt] plot coordinates {(1,3) (2,4) (3,5) (4,6) (5,7) (6,8) (7,9)};
			\node[anchor=west] at (7.15,9) {image tokens};
			\draw[line width=0.9pt,black!55] plot coordinates {(5,3) (6,4) (7,5)};
			\node[anchor=west,text=black!70] at (7.15,5) {text tokens};
			\draw[line width=0.9pt,black!55,dashed] plot coordinates {(1,4) (2,3) (3,2) (4,1)};
			\node[anchor=west,text=black!70] at (4.15,1) {captions};
			\draw[line width=0.9pt,dotted] plot coordinates {(1,3) (7,3)};
			\node[anchor=west] at (7.15,3) {latent prediction};
		\end{tikzpicture}
		\caption{The cost of learning level $\ell$, given the levels below it, for each signal in a hierarchy with $L=8$ and words at $d=4$. A learner anchored at the leaves pays more for every level it climbs. A learner anchored at the words pays more for every level it moves away from them, upward through text and downward through captions.}
		\label{fig-anchors}
	\end{figure}

	Under the token law of \cref{tab-laws}, level $\ell>d$ therefore costs $v\,m^{\ell-d+2}$ sentences and $v\,m^{\ell+2}$ images. Text is cheaper by $m^{d}$, the very factor that captions cost on the way down. \Cref{fig-anchors} shows the two sides of this symmetry and \cref{tab-routes} adds up the routes. Images teach the levels up to $d$ at the cost of the highest of them. Sentences teach the levels above $d$ at the cost of the highest of them, which is level $L-1-d$ of the hierarchy of \cref{prop-shortcut}. Pairs follow \cref{thm-naming,thm-captions}.
	
	\begin{table}[t]
		\caption{Samples needed on each route to learn levels $1$ to $L-1$ and the lexicon, up to constants and logarithms. Perception by tokens, text by tokens. With latent prediction the entries $m^{d+2}$ and $m^{j+2}$ become $m^{3}$.}
		\label{tab-routes}
		\begin{center}
			\begin{small}
				\begin{tabular}{lccc}
					\toprule
					Route & Images & Pairs & Sentences \\
					\midrule
					Perception first & $v\,m^{d+2}$ & $v\log v$ & $v\,m^{L-d+1}$ \\
					Language first & $0$ & $v\,m^{d}$ & $v\,m^{L-d+1}$ \\
					Mixed, perception to $j$ & $v\,m^{j+2}$ & $v\,m^{d-j}$ & $v\,m^{L-d+1}$ \\
					No language & $v\,m^{L+1}$ & $0$ & $0$ \\
					\bottomrule
				\end{tabular}
			\end{small}
		\end{center}
		\vskip -0.1in
	\end{table}
	
	\begin{corollary}[Meet in the middle]
		\label{cor-middle}
		Suppose perception is learned by token prediction up to a level $j\ge 1$ and captions teach levels $j+1$ to $d$. If one pair costs as much as $\varrho$ unpaired images, the total cost $v\,m^{j+2}+\varrho\,v\,m^{d-j}$, as a function of a real $j$, is smallest at $j^\star=\tfrac12(d-2+\log_m\varrho)$, where it equals $2v\sqrt{\varrho}\,m^{d/2+1}$.
	\end{corollary}
	
	At equal prices the best mixed route costs about $m^{d/2}$ where the pure routes cost about $m^{d}$. With latent prediction the trade disappears, since perception reaches the words at a cost that does not grow with $d$ and the perception-first row of \cref{tab-routes} dominates the others. The rows also show what language is for. Without it, the top of the hierarchy costs $v\,m^{L+1}$ images. With it, the same levels cost $v\,m^{L-d+1}$ sentences. A learner that sees first and reads later pays the smaller price on both sides of the words.
	
	\Cref{fig-anchors} is the form that the asymmetries of the introduction take in the model. For a learner anchored at the leaves the cost grows with the level, so the most abstract rules are the hardest. For a learner anchored at the words the cost grows with the distance from the words in both directions. On the side of perception its hardest rules are the lowest ones, the ones that a child's perception masters first.
	
	\begin{figure*}[t]
		\centering
		\includegraphics[width=0.7156\textwidth]{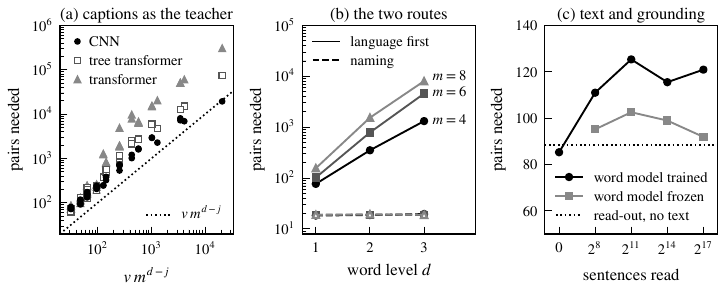}\hfill
		\includegraphics[width=0.2815\textwidth]{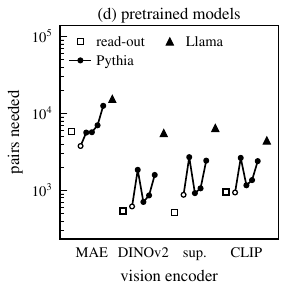}
		\caption{Pairs needed in Experiments 3 to 6. (a) Experiment 3, every setting with $v=16$ and $s=2$ for the three networks, against $v\,m^{d-j}$. (b) Experiment 4, the language-first learner (solid) and naming by the perception-first learner (dashed) as the word level $d$ grows. (c) Experiment 5, pairs needed to name a patch shown alone against the number of sentences read by the word model. The dotted line is the read-out, which uses no text. (d) Experiment 6, one group per trained vision encoder, where sup.\ is the supervised encoder. The square is the read-out without a language model, the joined points are the Pythia checkpoints with more text from left to right, and the triangle is Llama. Open markers have read no text.}
		\label{fig-results}
	\end{figure*}

	\section{Experiments}
	\label{sec-experiments}
	
	Experiments 1 through 5 use data generated by the model from \cref{sec-setup}, and Experiment 6 uses natural images and pretrained models. Experiments 2 through 6 are run with three random seeds. Settings are listed in \cref{app-experiments}. The sample complexity $n^\star$ of a learner is the number of training samples needed for 90 percent accuracy on new data, obtained by interpolation on a grid of sizes that doubles at each step.
	
	\textbf{Experiments 1 and 2, exact conclusions.} Two experiments without training test \cref{lem-decay} and \cref{thm-naming} on random rules and are described in \cref{app-experiments}. The measured signal decay deviates from the lemma by at most 3 percent, and the simulated matching error rate deviates from the theorem's formula by at most 0.007 (\cref{tab-results}). Experiment 1 also measures how often \cref{ass-regular} holds. Identical word profiles of two symbols violate part (b), occurring in 14 to 48 percent of random rules when $m=2$, 3 to 5 percent when $m=4$, and at most 0.3 percent when $m\ge8$ (\cref{tab-regular}).
	
	\textbf{Experiment 3, using captions as teachers.} Each pair shows a patch and its word. For each $(d,j)$ satisfying $j<d\le 4$ and each $m$ between $2$ and $6$, three networks receive the patch written at level $j$ and are trained from scratch to output the word. The convolutional network uses one layer per level to be learned, with a kernel and stride of $s$, so its layers follow the tree. The transformer has four layers, reading the tokens with learned positions. The tree transformer is the same transformer, except that each layer's attention is restricted to the tokens below a node, and that node is one level higher at each layer. \Cref{thm-captions} predicts that $n^\star$ grows as $v\,m^{d-j}$, and depends on $d$ and $j$ only through $d-j$. The first test is the slope of $\log n^\star$ against $(d-j)\log m$, predicted to be 1. The second test compares settings with the same $d-j$ but different $d$.
	The slope of the convolutional network is $0.95\pm0.01$, of the tree transformer $1.13\pm0.02$, and of the transformer $1.43\pm0.03$. In all three networks, the $n^\star$ values of settings with the same $d-j$ differ by at most a factor of $1.34$ (\cref{tab-results,fig-results}). The convolutional network stays close to this law. A network that must also find the tree incurs extra effort at each level, as reported by \citet{cagnetta2025scaling} on the same data model for next-token prediction. Telling the transformer where the tuples are eliminates most of this extra effort. Regarding vocabulary size, only the slope of the convolutional network is close to 1.
	
	\textbf{Experiment 4, two routes.} Each scene has $s$ patches. The perception-first learner is never trained on labels. It constructs levels $1$ to $d$ on unpaired scenes using latent clustering \citep{korchinski2026latents}. This method groups tuples at each level by the symbols appearing around them, and the learner then names these clusters using matching. The language-first learner is a convolutional network trained from scratch on patches of captioned scenes. As $d$ and $m$ change, we measure the unpaired scenes required for clustering, predicted to grow as $v\,m^{3}$ regardless of $d$, the pairs required for naming, predicted to be independent of $d$ and $m$, and those required for the language-first learner, predicted to grow as $v\,m^{d}$.
	The number of unpaired scenes required for clustering is 3.1 to 11.9 times $v\,m^{3}$, increasing by a factor of 1.7 to 3.8 from $d=1$ to $d=3$. Naming then requires 18.4 to 19.6 pairs across all $d$ and $m$, while \cref{thm-naming} gives $(v/K)\log 10\approx18.4$. At $m=4$, the language-first learner requires 77 pairs at $d=1$, 1317 at $d=3$, and 156 and 8045 respectively at $m=8$, representing increases by factors of 17 and 51.
	
	\textbf{Experiment 5, text and grounding.} Each scene has eight patches. The word model is a bidirectional transformer over the eight words of a caption. It first reads $2^{8}$ to $2^{17}$ sentences, learning to complete masked words. Then, a patch encoder is trained on pairs, using its output to replace the word embeddings. The word model is either frozen or trained further. This is the pipeline of a language model connected to the encoder, at small scale. The training scene either displays all patches or a random subset. The controls are the same pipeline with a word model that has read nothing, and the same encoder with a linear read-out. \Cref{prop-context} predicts that a word can be guessed from a sibling's word with an accuracy of at least 0.2, while \cref{thm-text} predicts that text does not reduce the pairs needed to name a patch displayed individually.
	The word models guess a word from a sibling's word with accuracy 0.32 to 0.35, with the best possible value being 0.36 (\cref{tab-guess}). When training with subsets of patches, the number of pairs required to name a patch displayed individually is 1.08 to 1.47 times that without text (\cref{fig-results}). When training with entire scenes, no pipeline achieves 90 percent accuracy on patches displayed individually, while the number of pairs required with text on entire scenes is 1.2 to 3.1 times that without text (\cref{tab-text}). Guesses from context do not reduce the pairs required. Learners who have seen few pairs cannot name the neighbors, while those who have seen many no longer need them.
	
	\textbf{Experiment 6, pretrained models.} The final experiment uses natural images and pretrained models. A frozen vision encoder transforms each image in 70 classes of CIFAR-100 \citep{krizhevsky2009cifar} into a feature vector, and a linear layer is trained on pairs of an image and a caption ending with the name of its class. This linear layer is either connected to a frozen language model, which must complete the caption with this name \citep{merullo2023linearly}, or is not connected to a language model and is used directly as a read-out to the 70 class names. The encoders are vision transformers, and the weights are random or trained. Training methods include masked autoencoding \citep[MAE,][]{he2022mae}, self-distillation \citep[DINOv2,][]{oquab2024dinov2}, using class labels \citep[supervised,][]{dosovitskiy2021vit}, and using captions \citep[CLIP,][]{radford2021clip}. The language models are Pythia \citep{biderman2023pythia} saved at five training stages, with text read from zero to $3.0\times10^{11}$ tokens, and Llama \citep{meta2024llama}, which has read about $9\times10^{12}$. An encoder's target is 90 percent of the accuracy of its read-out with all 35,000 pairs, where $n^\star$ is the number of pairs the learner needs to reach it. The model predicts that $n^\star$ depends on the encoder and is not lowered by text.
	The read-out requires 516 pairs with a supervised encoder, 541 with DINOv2, 957 with CLIP, 5850 with MAE, and 17308 with random weights (\cref{fig-results,tab-real}). DINOv2 learns through latent prediction and MAE through pixel reconstruction. The tenfold gap between them is consistent with \cref{tab-laws}. Their training images also differ, 142 million against 1.3 million. Regardless of the encoder, the learners requiring the fewest pairs have read no text. This holds at each encoder's target and at fixed accuracies of 30, 50, and 70 percent. Learners who have read text require 1.14 to 17.2 times as many pairs as the best learners who have not (\cref{tab-real-fixed}). \Cref{app-experiments} compares the Pythia checkpoints.
	
	\begin{table}[t]
		\caption{Predictions and measurements. A slope is the least-squares slope of $\log n^\star$ against the stated quantity, with its standard error. The spread is the largest $n^\star$ over the smallest among the word levels $d$ that share one value of $d-j$. A range covers the settings of an experiment.}
		\label{tab-results}
		\begin{center}
			\begin{small}
				\setlength{\tabcolsep}{3.5pt}
				\begin{tabular}{llcc}
					\toprule
					Exp. & Quantity & Pred. & Measured \\
					\midrule
					1 & decay on one path over $2\lambda^{h}$ & $1$ & 0.98 to 1.03 \\
					1 & pooled decay over $2(\lambda/s)^{h}$ & $1$ & 0.98 to 1.02 \\
					2 & gap, formula against simulation & $0$ & at most 0.007 \\
					2 & pairs at error 0.1 over $\frac{v}{K}\log 10$ & $1$ & 0.95 to 1.07 \\
					3 & slope in $(d-j)\log m$, CNN & $1$ & $0.95\pm0.01$ \\
					3 & same, tree transformer & $1$ & $1.13\pm0.02$ \\
					3 & same, transformer & $1$ & $1.43\pm0.03$ \\
					3 & slope in $\log v$, CNN & $1$ & $0.92\pm0.03$ \\
					3 & same, tree transformer & $1$ & $0.65\pm0.04$ \\
					3 & same, transformer & $1$ & $0.64\pm0.07$ \\
					3 & spread of $n^\star$ at fixed $d-j$ & $1$ & at most 1.34 \\
					4 & clustering, slope in $\log m$ & $3$ & 2.7 to 4.5 \\
					4 & clustering, slope in $d$ & $0$ & 0.18 to 0.58 \\
					4 & naming, slope in $d$ & $0$ & $-0.01$ to 0.02 \\
					4 & language first, slope in $d\log m$ & $1$ & $0.99\pm0.02$ \\
					5 & guess from the sibling & $\ge 0.2$ & 0.32 to 0.35 \\
					5 & pairs, text over no text & $\ge 1$ & 1.08 to 1.47 \\
					6 & pairs, text over best without & $\ge 1$ & 1.14 to 17.2 \\
					\bottomrule
				\end{tabular}
			\end{small}
		\end{center}
		\vskip -0.1in
	\end{table}

	\section{Discussion}
	\label{sec-discussion}
	
	\textbf{Interpreting existing systems.} The model provides one interpretation of how vision is integrated into language models. CLIP learned to see from captions, using 400 million pairs \citep{radford2021clip}. LLaVA used 595,000 pairs to connect an encoder that could already see to a frozen language model, training nothing except a projection \citep{liu2023llava}. Encoders trained only on images achieved the level of encoders trained on captions \citep{fan2025scaling}. In the model, these three represent the costly descent in \cref{thm-captions}, the inexpensive naming in \cref{thm-naming}, and the perception-first row in \cref{tab-routes}. Language models are weak at what the senses provide \citep{li2025core,xu2025grounding}, which aligns with \cref{thm-captions,thm-text}. According to these two theorems, text cannot teach anything below the word level, while captions can, but at a high cost.
	
	\textbf{Interpreting development.} The same interpretation applies to children. The earliest words name things that perception has already distinguished \citep{gleitman2005hard}, which is the cheap naming in \cref{thm-naming}. Words for invisible things appear later and are learned through language, which is the shortcut in \cref{prop-shortcut}. Visual grounding helps most when text is scarce \citep{zhuang2024visual}, and in the model, levels above the word level can be learned from both scenes and sentences.
	
	\textbf{Predictions for systems.} For a system that integrates vision with a language model, three predictions follow. The number of pairs required depends on how many levels below the word level the encoder's features are, not on how much text the language model has read. Encoders trained with latent prediction on unpaired images require the fewest pairs. Once the system can name the neighbors, text allows it to guess something from them, while for items displayed alone, text does not change its recognition. Experiment 6 tests the first two on pretrained models.
	
	\textbf{Words at different levels.} Human language names things at many levels. If captions also contain words for symbols at a level below $d$, the reduction in \cref{thm-captions} applies to that level, and the number of pairs is determined by the most specific words in the captions. In this case, detailed captions are exponentially more valuable than coarse captions, consistent with existing understanding of label granularity \citep{hong2023granularity}.
	
	\textbf{Things that no image can show.} In the model, a scene covers the entire tree. If an image only shows the portion below a node at level $k < L$, then rules above $k$ can only be seen in text. No number of images can teach them. Then perception-first learners rely on text at these levels just as much as language-first learners. The two routes differ only below the word level.
	
	\textbf{Fixed targets and moving targets.} Latent prediction eliminates the exponential cost on the perception side because its target moves upwards with the learner. Each level is learned from a target one level away. Captions do not offer this option. A word remains at level $d$, and each level between it and the leaves weakens what it says about the leaves.
	
	\textbf{Order and signals.} Here, order matters only through the signal teaching each level, nothing else. A learner who retains all the data and freezes nothing can use these three types of data in any order. The two routes differ because a child's perception is taught by perception, while the perception of a language-first system is taught by words. A language-first system that trains its encoder on unpaired images follows the perception-first route. A model trained on all modalities from the start \citep{shukor2025scaling} follows the language-first route if its only signal is predicting words, and a hybrid route if it also learns from images alone, such as predicting images.
	
	\textbf{Scope.} The model has only one word level, while human language names things at many levels. The rules are random, making each level independent and giving \cref{thm-text} a precise form. Text describing what things look like would count as shared structure. The lower bound in \cref{thm-captions} refers to the co-occurrence of tuples and words, i.e., the signal that gradient descent on the caption loss follows \citep{cagnetta2024rhm}, while \cref{thm-naming,thm-text} hold for any learner. In the model, learners observe without acting, while children also learn by interacting with the world. Forgetting and frozen components are not modeled, and they would make order matter in another way. Experiment 6 involves a set of images with 70 names, encoders of one size, and language models with up to about one billion parameters.
	
	\section*{AI Use Statement}
	
	Generative AI tools were used to aid and polish the writing of this paper, to support the retrieval and discovery of related work, and to support the verification of portions of the experimental code. All AI-assisted content was independently verified, and all references identified with AI assistance were checked against the original publications. The authors take full responsibility for the final content of this work.
	
	\section*{Impact Statement}
	
	This paper presents work whose goal is to advance the field of Machine Learning. There are many potential societal consequences of our work, none which we feel must be specifically highlighted here.
	
	\bibliography{example_paper}
	\bibliographystyle{icml2027}
	
	\newpage
	\appendix
	\onecolumn
	\section{Proofs}
	\label{app-proofs}
	
	\subsection{Signal Decay}
	\label{app-decay}
	
	\begin{proof}[Proof of \cref{lem-decay}]
		For a level $\ell$ and a position $i\in\{1,\dots,s\}$ let $T_\ell^{(i)}$ be the $v\times v$ matrix with entries
		\begin{equation*}
			T_\ell^{(i)}(b,a)=\frac1m\,\bigl|\{\tau\in R_\ell(b) \text{ with } \tau_i=a\}\bigr| ,
		\end{equation*}
		the probability that a symbol $b$ of level $\ell$ has the child $a$ at position $i$. If the path from the node to the descendant goes through the positions $i_{t+h},\dots,i_{t+1}$, then $Q=T_{t+h}^{(i_{t+h})}\cdots T_{t+1}^{(i_{t+1})}$, with rows indexed by the symbol of the node.
		
		We first show that for a fixed level $\ell$ and position $i$, and for every vector $u\in\mathbb{R}^v$ whose entries sum to zero and that is independent of $R_\ell$,
		\begin{equation}
			\label{eq-onestep}
			\E\bigl[\,\|u\,T_\ell^{(i)}\|_2^2 \,\big|\, u\bigr]=\lambda\,\|u\|_2^2 .
		\end{equation}
		Write $T$ for $T_\ell^{(i)}$. List the grammatical tuples of level $\ell-1$ as $\tau_{b,r}$, the $r$-th tuple of the symbol $b$, with $b\in\V_\ell$ and $1\le r\le m$. By construction they form a uniformly random ordered selection of $mv$ distinct tuples out of $v^s$. Fix a symbol $a$ and let $X_{b,r}$ be the indicator that $\tau_{b,r}$ has $a$ at position $i$. Each tuple is uniform on $\V_{\ell-1}^s$, so $\E X_{b,r}=1/v$. Two distinct selected tuples form a uniformly random ordered pair of distinct tuples, and $v^{s-1}(v^{s-1}-1)$ of the $v^s(v^s-1)$ such pairs have $a$ at position $i$ in both. For two different index pairs this gives
		\begin{equation*}
			\E\,X_{b,r}X_{b',r'}=\frac{v^{s-1}-1}{v\,(v^{s}-1)}=\frac1{v^2}+\gamma ,
			\qquad \gamma=-\frac{v-1}{v^2\,(v^s-1)} .
		\end{equation*}
		Since $T(b,a)=\frac1m\sum_r X_{b,r}$, we get $\E\,T(b,a)^2=\frac1{mv}+\frac{m-1}{m}\bigl(\frac1{v^2}+\gamma\bigr)$ and, for $b\ne b'$, $\E\,T(b,a)T(b',a)=\frac1{v^2}+\gamma$. Therefore
		\begin{align*}
			\E\Bigl[\Bigl(\sum_b u_b T(b,a)\Bigr)^2 \,\Big|\, u\Bigr]
			&=\sum_b u_b^2\,\E\,T(b,a)^2+\sum_{b\ne b'}u_bu_{b'}\Bigl(\frac1{v^2}+\gamma\Bigr) \\
			&=\|u\|_2^2\Bigl(\E\,T(b,a)^2-\frac1{v^2}-\gamma\Bigr)+\Bigl(\sum_b u_b\Bigr)^2\Bigl(\frac1{v^2}+\gamma\Bigr) .
		\end{align*}
		The last term vanishes because the entries of $u$ sum to zero. The bracket in the first term equals
		\begin{equation*}
			\frac1{mv}-\frac1m\Bigl(\frac1{v^2}+\gamma\Bigr)=\frac1m\cdot\frac{v-1}{v^2}\cdot\frac{v^s}{v^s-1} .
		\end{equation*}
		Summing over the $v$ symbols $a$ gives \eqref{eq-onestep} with $\lambda=\frac{v-1}{mv}\cdot\frac{v^s}{v^s-1}$, which is the value in the statement.
		
		Now let $u_0=e_b-e_{b'}$, the difference of two unit vectors, and $u_k=u_{k-1}T_{t+h-k+1}^{(i_{t+h-k+1})}$ for $k=1,\dots,h$, so that $u_h=Q(\cdot\mid b)-Q(\cdot\mid b')$. The rows of every $T$ sum to one, so the entries of every $u_k$ sum to zero. The vector $u_{k-1}$ is a function of the rules of levels $t+h,\dots,t+h-k+2$, which are independent of the rules of level $t+h-k+1$. Applying \eqref{eq-onestep} $h$ times and taking expectations gives $\E\|u_h\|_2^2=\lambda^h\|u_0\|_2^2=2\lambda^h$.
		
		For a descendant drawn uniformly, the position at each level is uniform and independent of the others, so the transition at level $\ell$ is $\bar T_\ell=\frac1s\sum_i T_\ell^{(i)}$. Let $X_{b,r,i}$ be the indicator that $\tau_{b,r}$ has $a$ at position $i$. For two positions of the same tuple the product has expectation $1/v^2$, because a single tuple is uniform. For two different tuples and the same position it is $1/v^2+\gamma$ as before. For two different tuples and two different positions, $v^{2s-2}-v^{s-2}$ of the $v^s(v^s-1)$ ordered pairs of distinct tuples qualify, and the expectation is exactly $1/v^2$. Counting the three kinds of products in $\bar T_\ell(b,a)=\frac1{sm}\sum_{r,i}X_{b,r,i}$ gives
		\begin{equation*}
			\E\,\bar T_\ell(b,a)^2=\frac1{smv}+\frac{sm-1}{sm\,v^2}+\frac{(m-1)\gamma}{sm},
			\qquad
			\E\,\bar T_\ell(b,a)\bar T_\ell(b',a)=\frac1{v^2}+\frac{\gamma}{s}\quad(b\ne b') ,
		\end{equation*}
		whose difference is $\frac1{sm}\cdot\frac{v-1}{v^2}\cdot\frac{v^s}{v^s-1}$. The argument above then goes through with $\lambda/s$ in place of $\lambda$.
	\end{proof}
	
	The lemma concerns the law of a descendant given its ancestor. \Cref{ass-regular} concerns the law of an ancestor, the concept, given a descendant. The next lemma shows that the two have the same average size when symbols are equally frequent.
	
	\begin{lemma}
		\label{lem-backward}
		Let $A$ be the symbol of a node and $B$ the symbol of one of its descendants, and suppose both are uniform on their alphabets. Let $Q(\cdot\mid a)$ be the law of $B$ given $A=a$ and $\omega_b$ the law of $A$ given $B=b$. Then the average of $\|\omega_b-\omega_{b'}\|_2^2$ over the pairs $b\ne b'$ equals the average of $\|Q(\cdot\mid a)-Q(\cdot\mid a')\|_2^2$ over the pairs $a\ne a'$.
	\end{lemma}
	
	\begin{proof}
		Let $F$ be the $v\times v$ matrix with entries $F(a,b)=Q(b\mid a)$. Its rows sum to one. Its columns sum to $\sum_a Q(b\mid a)=v\Pr(B=b)=1$, and by Bayes' rule $\omega_b(a)=F(a,b)$. For any $v\times v$ matrix, $\sum_{a\ne a'}\|F(a,\cdot)-F(a',\cdot)\|_2^2=2v\|F\|_F^2-2\sum_b\bigl(\sum_aF(a,b)\bigr)^2$, where $\|F\|_F$ is the Frobenius norm, and this equals $2v\|F\|_F^2-2v$ because the columns of $F$ sum to one. The same computation on the columns gives the same value because the rows sum to one. Both sums have $v(v-1)$ terms.
	\end{proof}
	
	With \cref{lem-decay}, the squared distance between the word profiles of two symbols of level $t$ is $2\lambda^{d-t}$ on average over pairs and over the rules when symbols are equally frequent, which is the scale that part (b) of \cref{ass-regular} asks for.
	
	\subsection{Naming}
	
	\begin{proof}[Proof of \cref{thm-naming}]
		Let $S_n$ be the set of concepts that appear in the $n$ scenes. The scenes are independent, so a concept $a$ is absent from $S_n$ with probability $(1-r_a)^n$. The concept of a fresh patch is $a$ with probability $p_a$, independently of the $n$ scenes.
		
		(i) Matching has seen the word of every concept in $S_n$, because the caption lists the words of the patches in order. It names a fresh patch correctly whenever the concept of the patch is in $S_n$. Its error is therefore at most $\E\,\Gamma_n=\sum_a p_a(1-r_a)^n$. A concept with $p_a>0$ has $r_a\ge r_{\min}>0$, so $\sum_a p_a(1-r_a)^n\le(1-r_{\min})^n\le\exp(-n\,r_{\min})$.
		
		(ii) The learner works with renamed concepts. In these names the lexicon is $\tilde\pi=\pi\circ\sigma^{-1}$, which is uniform over the one-to-one maps onto $\W$ and independent of the rules and of the scenes. The learner observes the renamed concept strings of the $n$ scenes and their captions. The law of the concept strings does not involve $\tilde\pi$, and the captions are a function of the concept strings and of the restriction of $\tilde\pi$ to $\sigma(S_n)$. It follows that, conditionally on everything the learner has observed and on any knowledge of the rules, the restriction of $\tilde\pi$ to the concepts outside $\sigma(S_n)$ is a uniformly random one-to-one map onto the words that have not been observed. There are $U_n$ such concepts and $U_n$ such words. If the concept of the fresh patch is outside $S_n$, every answer is correct with conditional probability at most $1/U_n$. The conditional probability of an error is therefore at least $\Gamma_n(1-1/U_n)$, with the convention that this is zero when $U_n=0$. Taking expectations gives the first inequality. The second follows from $\Gamma_n/U_n\le\max_a p_a$.
	\end{proof}
	
	\begin{proof}[Proof of \cref{prop-nopairs}]
		Let $P$ be the law of $x^{(d)}$ written with the learner's names for the concepts, and let $\tilde\pi$ be the lexicon in these names, as in the previous proof. The law of sentences is the image $\tilde\pi_\#P$ of $P$ under $\tilde\pi$ applied to every symbol. A one-to-one map $\pi'$ onto $\W$ is consistent with what the learner knows if and only if $\pi'_\#P=\tilde\pi_\#P$, that is, if and only if $g=\tilde\pi^{-1}\circ\pi'$ satisfies $g_\#P=P$. This proves the first claim, and the second is a restatement. A permutation $g$ with $g_\#P=P$ preserves the frequency of every concept, since the frequency of $a$ under $P$ is the frequency of $g(a)$ under $g_\#P$. If no two concepts have the same frequency, $g$ is the identity.
	\end{proof}
	
	\subsection{Captions as the Teacher}
	
	Throughout this subsection, the opening tuple of a patch at level $t-1$ is the tuple formed by the first $s$ symbols of the patch at level $t-1$. Its parent is the first symbol of the patch at level $t$.
	
	\begin{proof}[Proof of \cref{thm-captions}, part (i)]
		The level-$j$ string of a patch is generated from the concept of the patch by the rules $R_d,\dots,R_{j+1}$ and does not involve the rules below level $j+1$. The word is the image of the concept under $\pi$. The pair is therefore distributed as the leaves and the label of a hierarchy with these $d-j$ levels of rules, whose top symbol has the law of a concept. The renaming of the symbols of level $j$ is a fixed one-to-one map of the input alphabet and does not change the learning problem.
	\end{proof}
	
	\begin{proof}[Proof of \cref{thm-captions}, part (ii)]
		We use two standard facts. First, if $N$ is binomial with parameters $n$ and $q$, then $\Pr(N\le nq/2)\le\exp(-nq/8)$. Second, if $\hat\omega$ is the empirical law of $N$ independent draws from a law $\omega$ on a finite set, then for every $\eta\in(0,1)$, with probability at least $1-\eta$,
		\begin{equation}
			\label{eq-mcdiarmid}
			\|\hat\omega-\omega\|_2\le\frac{1+\sqrt{\log(1/\eta)}}{\sqrt N} .
		\end{equation}
		Indeed $\E\|\hat\omega-\omega\|_2\le(\E\|\hat\omega-\omega\|_2^2)^{1/2}\le N^{-1/2}$, changing one draw moves $\|\hat\omega-\omega\|_2$ by at most $\sqrt2/N$, and the bounded differences inequality \citep{boucheron2013concentration} gives a deviation above the mean of at most $\sqrt{\log(1/\eta)/N}$ with probability $1-\eta$.
		
		For a level $t$ with $j<t\le d$ and a grammatical tuple $\tau$ of level $t-1$, let $N_\tau$ be the number of pairs whose first patch has the opening tuple $\tau$, and $\hat\omega_\tau$ the empirical law of the words of these pairs. Both are defined from the true symbols. The opening tuple is $\tau$ with a probability $q_\tau\ge\cbal/(vm)$ by part (a) of \cref{ass-regular}, so $N_\tau$ is binomial with parameters $n$ and $q_\tau$. Given which pairs have the opening tuple $\tau$, their words are independent draws from the word profile $\omega_a$ of the parent $a$ of $\tau$, because the pairs are independent and a symbol chooses its production independently of everything above it. Let $\eta=\delta/(2vm(d-j))$. There are at most $vm(d-j)$ pairs $(t,\tau)$. By the two facts and a union bound, with probability at least $1-vm(d-j)\exp(-n\cbal/(8vm))-\delta/2$, every such pair satisfies
		\begin{equation}
			\label{eq-good}
			N_\tau\ge\frac{n\,\cbal}{2vm}
			\qquad\text{and}\qquad
			\|\hat\omega_\tau-\omega_a\|_2\le\bigl(1+\sqrt{\log(1/\eta)}\bigr)\sqrt{\frac{2vm}{n\,\cbal}} .
		\end{equation}
		Under the condition on $n$ in the statement, and using $(1+\sqrt z)^2\le2(1+z)$, $\csep\le1$ and $\lambda\le1$, the first probability is at most $\delta/2$, the first bound in \eqref{eq-good} is at least one, and the second is at most $\frac15\csep\lambda^{(d-j-1)/2}\le\frac15\csep\lambda^{(d-t)/2}$ for every $t>j$.
		
		On this event we show by induction on $t$ that the learner writes every patch correctly at level $t$, up to a renaming of the symbols. This holds at level $j$ by hypothesis. Suppose it holds at level $t-1$. Then the counts and empirical laws of the learner are the $N_\tau$ and $\hat\omega_\tau$ above, and every grammatical tuple has been seen. If $t<d$, two synonyms have empirical laws within $\frac25\csep\lambda^{(d-t)/2}<\theta_t$ of each other and are merged. Two tuples with different parents have empirical laws at distance at least $\csep\lambda^{(d-t)/2}-\frac25\csep\lambda^{(d-t)/2}>\theta_t$ by part (b) of \cref{ass-regular} and are not merged. The merged groups are therefore the symbols of level $t$, and since the rules are the same at every position, rewriting all tuples of all patches by their group writes the patches correctly at level $t$. If $t=d$, the word profile of a symbol is a point mass at its word, the empirical laws are exact, and the groups are the words. A fresh patch consists of grammatical tuples only, so it is rewritten correctly at every level and receives its word.
	\end{proof}
	
	\begin{proof}[Proof of \cref{thm-captions}, part (iii)]
		Let $N,N'$ be the numbers of pairs whose first patch has the opening tuple $\tau$ and $\tau'$ at level $j$, and let $\mathbf w,\mathbf w'$ be the corresponding lists of words. Under the true rules, given $(N,N',\mathbf w)$ the words in $\mathbf w'$ are $N'$ independent draws from $\omega_{a'}$. Consider the alternative in which $(N,N',\mathbf w)$ has the same law and the words in $\mathbf w'$ are independent draws from $\omega_a$, as they would be if $\tau'$ were a synonym of $\tau$. By Pinsker's inequality and the additivity of the Kullback-Leibler divergence over independent draws \citep{tsybakov2009introduction}, the total variation distance between the two laws of $\mathbf w'$ given $(N,N',\mathbf w)$ is at most $\sqrt{N'\,\KL(\omega_a\|\omega_{a'})/2}$. Averaging over $(N,N',\mathbf w)$ and using the concavity of the square root, the total variation distance between the two laws of $(N,N',\mathbf w,\mathbf w')$ is at most $\sqrt{\E N'\,\KL(\omega_a\|\omega_{a'})/2}\le\sqrt{n\,\Cbal\,\KL(\omega_a\|\omega_{a'})/(2vm)}$, which is at most $1/2$ under the condition on $n$. For any rule, the probability of declaring synonyms under the truth and the probability of declaring different parents under the alternative sum to at least one minus the total variation distance.
		
		For the remark after the theorem, $\KL(\omega_a\|\omega_{a'})\le\sum_w(\omega_a(w)-\omega_{a'}(w))^2/\omega_{a'}(w)$, which is at most $(v/c)\|\omega_a-\omega_{a'}\|_2^2$ when $\omega_{a'}(w)\ge c/v$ for every word $w$.
	\end{proof}
	
	\subsection{Text}
	
	\begin{proof}[Proof of \cref{thm-text}]
		Naming the concepts by their words replaces $R_d$ by $\tilde R_d=R_d\circ\pi^{-1}$, the tuples that each word can produce, and $R_{d+1}$ by $\tilde R_{d+1}$, obtained by applying $\pi$ to every symbol of every tuple of $R_{d+1}$. Let $G_{\mathrm{low}}=(R_1,\dots,R_{d-1},\tilde R_d)$ and $G_{\mathrm{up}}=(\tilde R_{d+1},R_{d+2},\dots,R_L)$.
		
		We first show that $G_{\mathrm{low}}$ and $G_{\mathrm{up}}$ are independent. The rules of different levels and the lexicon are independent. The law of $R_d$ is unchanged when the symbols of $\V_d$ are permuted, so the conditional law of $\tilde R_d$ given $\pi$ does not depend on $\pi$. The law of $R_{d+1}$ is unchanged when a permutation is applied to the symbols inside its tuples, so the conditional law of $\tilde R_{d+1}$ given $\pi$ does not depend on $\pi$ either. Given $\pi$, the two are independent because $R_d$ and $R_{d+1}$ are. Hence $\tilde R_d$ and $\tilde R_{d+1}$ are independent, and so are $G_{\mathrm{low}}$ and $G_{\mathrm{up}}$.
		
		A caption is a function of the root, of the productions chosen above level $d$, and of $G_{\mathrm{up}}$. Given its caption, an image is generated by $G_{\mathrm{low}}$ and by the productions chosen below level $d$. With the products taken over the pairs $(x,y)$ of $\mathcal D$, the joint law of all the variables has the density
		\begin{equation*}
			\Bigl[\,p(G_{\mathrm{low}})\prod_{(x,y)} p(x\mid y,G_{\mathrm{low}})\Bigr]\cdot\Bigl[\,p(G_{\mathrm{up}})\,p(\mathcal Y\mid G_{\mathrm{up}})\prod_{(x,y)} p(y\mid G_{\mathrm{up}})\Bigr] .
		\end{equation*}
		For fixed $\mathcal D$ this is a product of a function of $G_{\mathrm{low}}$ and a function of $(G_{\mathrm{up}},\mathcal Y)$. Hence, conditionally on $\mathcal D$, $G_{\mathrm{low}}$ is independent of $(G_{\mathrm{up}},\mathcal Y)$, which is the first claim.
		
		Let $\mathrm{loss}(o,G_{\mathrm{low}})$ be a loss, where $o$ is the output of the learner. For every learner, the expected loss is at least
		\begin{equation*}
			\E\Bigl[\,\min_o\,\E\bigl[\mathrm{loss}(o,G_{\mathrm{low}})\mid\mathcal D,\mathcal Y\bigr]\Bigr] .
		\end{equation*}
		By the first claim the inner conditional expectation equals $\E[\mathrm{loss}(o,G_{\mathrm{low}})\mid\mathcal D]$, and the resulting bound is the expected loss of the learner that outputs a minimizer of this quantity, which uses $\mathcal D$ alone. For the last claim, let the output be a map from patches to words and let the loss be the probability that the map misnames a patch generated by $G_{\mathrm{low}}$ from a word drawn from the fixed law.
	\end{proof}
	
	\begin{proof}[Proof of \cref{prop-context}]
		The $s$ patches lie below a node of level $d+1$ whose symbol $b$ has chosen one of its tuples, say the $r$-th. The pair $(b,r)$ is independent of $R_{d+1}$, since the law of $b$ depends on the rules above level $d+1$ only. Let $\nu$ be the number of grammatical tuples of level $d$ that agree with the chosen tuple at the $s-1$ positions of the other patches. The learner knows these $\nu$ tuples and guesses uniformly among them. It is right with probability at least $1/\nu$. Given the chosen tuple, the other $mv-1$ grammatical tuples are a uniform selection among the remaining $v^s-1$ tuples, and $v-1$ of these agree with the chosen tuple at the $s-1$ positions. Hence $\E\,\nu=1+(mv-1)(v-1)/(v^s-1)\le1+m\,v^{2-s}$, and by Jensen's inequality $\E[1/\nu]\ge1/\E\,\nu$.
	\end{proof}
	
	\begin{proof}[Proof of \cref{prop-shortcut}]
		The concept string $x^{(d)}$ is generated from the root by the rules $R_L,\dots,R_{d+1}$, and a sentence is its image under $\pi$. With the notation of the proof of \cref{thm-text}, sentences are the leaves of the hierarchy with rules $G_{\mathrm{up}}$, which has the law of a random hierarchy with $L-d$ levels. Level $\ell-d$ of this hierarchy is level $\ell$ of the full model.
	\end{proof}
	
	\begin{proof}[Proof of \cref{cor-middle}]
		The costs of the two stages are those of \cref{tab-laws} and of \cref{thm-captions}. The function $j\mapsto m^{j+2}+\varrho\,m^{d-j}$ is convex, and its derivative vanishes when $m^{j+2}=\varrho\,m^{d-j}$, that is at $j^\star=\frac12(d-2+\log_m\varrho)$, where both terms equal $\sqrt{\varrho}\,m^{d/2+1}$.
	\end{proof}
	
	\section{Experimental Details}
	\label{app-experiments}
	
	\textbf{Data.} Rules are randomly generated as in \cref{sec-setup}. Experiment 1 averages over 2000 random rule sets. Experiments 2 through 5 are run with three seeds, each seed determining the rules, data, and initial weights. In Experiment 6, each seed determines which pairs are drawn, the initial weights, and the batch order.
	
	\textbf{Networks and training.} The convolutional network has one convolution at each level between the input and labels, with kernel size $s$, stride $s$, 256 channels, rectified linear units, and a linear read-out. It is trained with Adam at learning rate $10^{-3}$. The transformer has four 128-width pre-norm layers with four heads, using learned positions, mean pooling, and a linear read-out. It is first linearly warmed up for 300 steps, then trained with Adam at learning rate $5\times10^{-4}$. The tree transformer adds a mask to this transformer's attention. At layer $k$, a token attends to the $s^{k}$ tokens below its ancestor $k$ levels up. Once $s^{k}$ reaches the input length, it attends to the entire input. It and the transformer start training with the same weights. Each batch has 256 samples. A run stops when the average training loss within 100 steps is below $10^{-3}$, but not before 300 steps. The code also ends a run at 120,000 steps in Experiment 3, and 30,000 in Experiments 4 and 5. Three runs hit this limit, all of the transformer at $m=6$, $d=4$, $j=0$ and 165,888 pairs. These runs ended with training loss near 0.1 and test accuracies between 0.09 and 0.16. All other runs on pairs stopped by the training loss threshold. Accuracy was measured on 20,000 new samples.
	
	\textbf{Sample complexity.} For each setting, the training set size started at one-eighth of the predicted size and kept doubling. The sweep stopped after two consecutive sizes with accuracy above 99.5 percent, and continued upwards until accuracy reached 90 percent, then downwards until it fell below that value. The value $n^\star$ is obtained by linear interpolation of accuracy against the logarithm of the size.
	
\begin{figure}[h]
		\centering
		\includegraphics[width=3.25in]{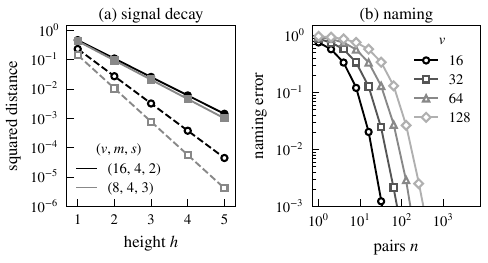}
		\caption{(a) The squared distance of \cref{lem-decay} measured on random rules (markers) against the height $h$, with the predictions $2\lambda^{h}$ for one path (solid lines, filled markers) and $2(\lambda/s)^{h}$ for pooled descendants (dashed lines, open markers). (b) The error of matching against the number of pairs (markers), with the formula of \cref{thm-naming} (lines), for scenes of four patches.}
		\label{fig-exact}
	\end{figure}

	\textbf{Experiment 1, signal decay.} For random rules, we multiplied the transition matrices at each level to precisely calculate the left side of \cref{lem-decay}, and compared its average over 2000 rule sets with $2\lambda^{h}$ and $2(\lambda/s)^{h}$, where $h$ is at most five. We did this for ten triples $(v,m,s)$, with $v$ from 8 to 32, $m$ from 2 to 16, and $s$ either 2 or 3. Under all settings, the ratio of the measured mean to the prediction ranged between 0.98 and 1.03 on a single path, and between 0.98 and 1.02 when pooling all descendants (\cref{fig-exact}).
	
	On the same rule sets, we measured two parts of \cref{ass-regular}, how evenly the symbols appeared and how far apart the word profiles of two symbols were, with the word $h$ levels above the symbol. For each rule set, we recorded the minimum distance between two word profiles in units of $\lambda^{h/2}$, whether two symbols have the same profile, the minimum and maximum probability of a symbol opening a patch in units of $1/v$ (the constants $\cbal$ and $\Cbal$ of this rule set), and the proportion of symbols that never open a patch (\cref{tab-regular}). The median minimum distance is between 0.22 and 0.90. Having the same word profile for two symbols violates part (b), occurring in 14 to 48 percent of random rules when $m=2$, 3 to 5 percent when $m=4$, and at most 0.3 percent when $m\ge8$. Symbols that never open a patch violate part (a). They account for 9 to 16 percent of symbols when $m=2$, approximately 1 percent when $m=4$, and at most 0.01 percent when $m\ge8$.
	
	\textbf{Experiment 2, naming.} The learner knows the concepts and names them using matching. For each setting, we precisely calculate $p_a$ and $r_a$, comparing the formula of \cref{thm-naming} with the simulated matching error rate and that of the optimal learner, who guesses from unused words. Across settings, $v$ ranges from 8 to 128, $m$ from 2 to 8, and scenes have 1 to 9 patches. The simulation averages over 2000 training sets for each $n$ from 1 to 4096. The curve predicted by the theorem depends on $v$ and $K$, not on $m$ or $d$. The maximum difference between the formula and the simulated matching error rate is 0.007 (\cref{fig-exact}). In 98.8 percent of the 429 cases, the error rate of the optimal learner falls between the theorem's two bounds, and in all cases within three standard errors of them. When the error rate drops to 0.1, the number of pairs used is 0.95 to 1.07 times $(v/K)\log 10$.
	
	\begin{table}[h]
		\caption{Experiment 1, the two parts of \cref{ass-regular} on 2000 draws of the rules. An entry is the range over the heights $h$ from 1 to 5. The three constants are medians over the draws, and $\cbal$ is taken over the symbols that open a patch. Equal profiles is the share of draws in which two symbols have the same word profile. Never open is the share of symbols that never open a patch.}
		\label{tab-regular}
		\begin{center}
			\begin{small}
				\begin{tabular}{cccccccc}
					\toprule
					$v$ & $m$ & $s$ & $\csep$ & Equal profiles (\%) & $\cbal$ & $\Cbal$ & Never open (\%) \\
					\midrule
					8 & 2 & 2 & 0.32 to 0.82 & 14.1 to 27.8 & 0.25 to 0.50 & 2.00 to 2.25 & 8.59 to 12.69 \\
					16 & 2 & 2 & 0.22 to 0.73 & 26.4 to 47.8 & 0.19 to 0.50 & 2.00 to 2.84 & 10.75 to 16.15 \\
					16 & 4 & 2 & 0.42 to 0.80 & 3.1 to 3.9 & 0.25 to 0.28 & 1.75 to 1.92 & 0.85 to 0.92 \\
					16 & 8 & 2 & 0.42 to 0.81 & 0.0 & 0.55 to 0.63 & 1.38 to 1.47 & 0.01 \\
					32 & 4 & 2 & 0.50 to 0.83 & 3.4 to 4.9 & 0.17 to 0.25 & 2.00 to 2.25 & 1.31 to 1.38 \\
					32 & 8 & 2 & 0.53 to 0.88 & 0.0 & 0.38 to 0.40 & 1.63 to 1.70 & 0.01 \\
					32 & 16 & 2 & 0.54 to 0.90 & 0.0 & 0.63 & 1.37 to 1.38 & 0.00 \\
					8 & 4 & 3 & 0.31 to 0.76 & 2.9 to 3.2 & 0.34 to 0.50 & 1.75 to 1.80 & 1.19 to 1.28 \\
					8 & 8 & 3 & 0.30 to 0.74 & 0.2 to 0.3 & 0.54 to 0.63 & 1.49 to 1.50 & 0.01 \\
					8 & 16 & 3 & 0.29 to 0.73 & 0.0 & 0.69 to 0.70 & 1.31 & 0.00 \\
					\bottomrule
				\end{tabular}
			\end{small}
		\end{center}
	\end{table}
	
	\textbf{Experiment 3.} It has 47 settings. Forty take $v=16$, $s=2$, $m\in\{2,3,4,6\}$, and all $(d,j)$ with $0\le j<d\le4$. Three take $v\in\{8,32,64\}$, and $s=2$, $m=3$, $d=3$, $j=0$. Four take $s=3$ and $v=8$, and $m\in\{2,4\}$, $d\in\{2,3\}$, $j=0$. Each setting is run with the three networks. The patch at level $j$ is given with its true symbols, randomly renamed. The slope in $(d-j)\log m$ of \cref{tab-results} is fitted on the forty settings with $v=16$. On these settings $n^\star$ divided by $v\,m^{d-j}$ is between 0.9 and 2.9 for convolutional networks, between 2.0 and 5.9 for tree transformers, and between 2.1 and 22.6 for transformers. The slope in $\log v$ is fitted on the four settings with $m=3$, $d=3$, and $j=0$. On the four settings with $s=3$ the slopes in $(d-j)\log m$ are $1.08\pm0.03$, $1.24\pm0.05$, and $1.63\pm0.08$ in the same order.
	
	\textbf{Experiment 4.} Settings have $v=16$, $s=2$, $m\in\{4,6,8\}$, $d\in\{1,2,3\}$, and $L=d+1$. Latent clustering describes each tuple by the distribution of symbols in its cousin tuples and uses $k$-means to split each level's tuples into $v$ clusters, with 20 restarts. Its accuracy is that of naming these clusters with infinitely many pairs. The number of unpaired scenes ranges from $2^{-5}$ to $2^{6}$ times $v\,m^{3}$. Naming is measured on $64\,v\,m^{3}$ unpaired scenes and averaged over 200 random draws of the pairs. The language-first learner is the convolutional network above, trained on all patches of captioned scenes.
	
	\textbf{Experiment 5.} The setup is $v=16$, $m=4$, $s=2$, $d=2$, $L=5$, so a scene has eight patches of four leaves. The word model is a transformer with the structure above, over the eight word positions. It is trained for 20000 steps, learning to output each word in a sentence from a copy in which each word is masked with a probability drawn uniformly once per sentence. Its guesses are scored on new sentences that give the sibling of the guessed word, all seven remaining words, or nothing. The best possible accuracy for each guess is computed from the rules (\cref{tab-guess}) on the same sentences.
	
	The patch encoder is the convolutional network with an output width of 128. It is trained on $4$ to $16384$ captioned scenes using word-based cross-entropy loss, with the word model frozen or trained together at learning rate $10^{-4}$. The weights of the word model that has read nothing are random and always trained. When a training scene displays some of its patches, the number displayed is drawn uniformly from one to eight, with mask embeddings in the other positions. The loss covers the displayed patches. When the whole scene is displayed, the loss covers all eight words. Read-outs are trained on single patches using the same encoder plus a linear layer to the words. All learners of a seed see the same scenes and start with the same encoder weights. Three scores are measured on new scenes, namely accuracy when displaying a single patch, with masks in the other seven positions, accuracy across the whole scene, and accuracy of linear read-outs fitted on the trained encoder's vectors for the training patches (\cref{tab-text}). All runs on pairs stopped because the training loss reached its target.
	
	When training with subsets of patches, at any number of pairs and with or without text, the accuracy across the whole scene differs from the accuracy on a single displayed patch by at most 0.03. With read-outs from the encoder as scores, the pairs required with text are 0.98 to 1.26 times those without text when training displays subsets of patches, and 1.08 to 1.39 times when it displays the whole scene.
	
	\begin{table}[h]
		\caption{Experiment 5, accuracy of guessing a word of a fresh sentence from its sibling, from all seven other words and from nothing, as a mean over three seeds.}
		\label{tab-guess}
		\begin{center}
			\begin{small}
				\begin{tabular}{lccc}
					\toprule
					Guess by & Sibling & All other words & Nothing \\
					\midrule
					Word model, $2^{8}$ sentences & 0.32 & 0.26 & 0.11 \\
					Word model, $2^{11}$ sentences & 0.34 & 0.47 & 0.12 \\
					Word model, $2^{14}$ sentences & 0.35 & 0.72 & 0.12 \\
					Word model, $2^{17}$ sentences & 0.35 & 0.74 & 0.12 \\
					\midrule
					Best possible & 0.36 & 0.80 & 0.12 \\
					Learner of \cref{prop-context} & 0.25 & -- & -- \\
					Bound of \cref{prop-context} & 0.20 & -- & -- \\
					\bottomrule
				\end{tabular}
			\end{small}
		\end{center}
	\end{table}
	
	\begin{table}[h]
		\caption{Experiment 5, captioned scenes needed for 90 percent accuracy, as a median over three seeds. A dash in the last three columns means that no seed reaches 90 percent with 16384 scenes.}
		\label{tab-text}
		\begin{center}
			\begin{small}
				\begin{tabular}{lllccc}
					\toprule
					Learner & Training shows & Sentences read & Patch alone & Whole scene & Read-out on the encoder \\
					\midrule
					Read-out & -- & -- & 88 & 88 & 89 \\
					\midrule
					Word model, trained & subset of patches & none & 85 & 92 & 82 \\
					Word model, trained & subset of patches & $2^{8}$ & 111 & 114 & 92 \\
					Word model, trained & subset of patches & $2^{11}$ & 125 & 127 & 102 \\
					Word model, trained & subset of patches & $2^{14}$ & 115 & 116 & 101 \\
					Word model, trained & subset of patches & $2^{17}$ & 121 & 120 & 103 \\
					Word model, frozen & subset of patches & $2^{8}$ & 95 & 99 & 81 \\
					Word model, frozen & subset of patches & $2^{11}$ & 103 & 102 & 91 \\
					Word model, frozen & subset of patches & $2^{14}$ & 99 & 95 & 86 \\
					Word model, frozen & subset of patches & $2^{17}$ & 92 & 94 & 86 \\
					\midrule
					Word model, trained & whole scenes & none & -- & 113 & 95 \\
					Word model, trained & whole scenes & $2^{8}$ & -- & 247 & 118 \\
					Word model, trained & whole scenes & $2^{11}$ & -- & 350 & 129 \\
					Word model, trained & whole scenes & $2^{14}$ & -- & 307 & 132 \\
					Word model, trained & whole scenes & $2^{17}$ & -- & 234 & 132 \\
					Word model, frozen & whole scenes & $2^{8}$ & -- & 147 & 108 \\
					Word model, frozen & whole scenes & $2^{11}$ & -- & 172 & 109 \\
					Word model, frozen & whole scenes & $2^{14}$ & -- & 131 & 103 \\
					Word model, frozen & whole scenes & $2^{17}$ & -- & 154 & 110 \\
					\bottomrule
				\end{tabular}
			\end{small}
		\end{center}
	\end{table}
	
	\textbf{Experiment 6.} Images are from CIFAR-100. A class is kept if its name, or the head noun of a two-word name, is a single token in both language model tokenizers. This leaves 70 classes with 35000 training and 7000 test images, scaled from 32 to 224 pixels. The encoders are base-size vision transformers. One has random weights, and the others are a masked autoencoder trained on ImageNet-1k \citep{he2022mae}, DINOv2 trained on 142 million images \citep{oquab2024dinov2}, a vision transformer trained with ImageNet-21k labels \citep{dosovitskiy2021vit}, and the CLIP image encoder trained on 400 million captioned images \citep{radford2021clip}. The features of an image concatenate the class token and the mean of the patch tokens after the last layer, giving 1536 numbers standardized over the training images. The language models are Pythia-410m at steps 0, 256, 2000, 16000, and 143000, where it has read $0$, $5.4\times10^{8}$, $4.2\times10^{9}$, $3.4\times10^{10}$, and $3.0\times10^{11}$ tokens respectively \citep{biderman2023pythia}, plus Llama-3.2-1B \citep{meta2024llama}, all frozen. An image is captioned as ``A photo of the'' followed by its name. A linear layer maps the feature to four input vectors of the language model, placed between the start token and the caption. The loss is the cross-entropy of the name over the whole vocabulary. At test time the answer is the highest-scoring name out of the 70. When training with all pairs, taking the answer over the whole vocabulary changes the accuracy by at most 0.018. The read-out is a linear layer from the feature to the 70 names.
	
\begin{figure}[h]
		\centering
		\includegraphics[width=0.8\textwidth]{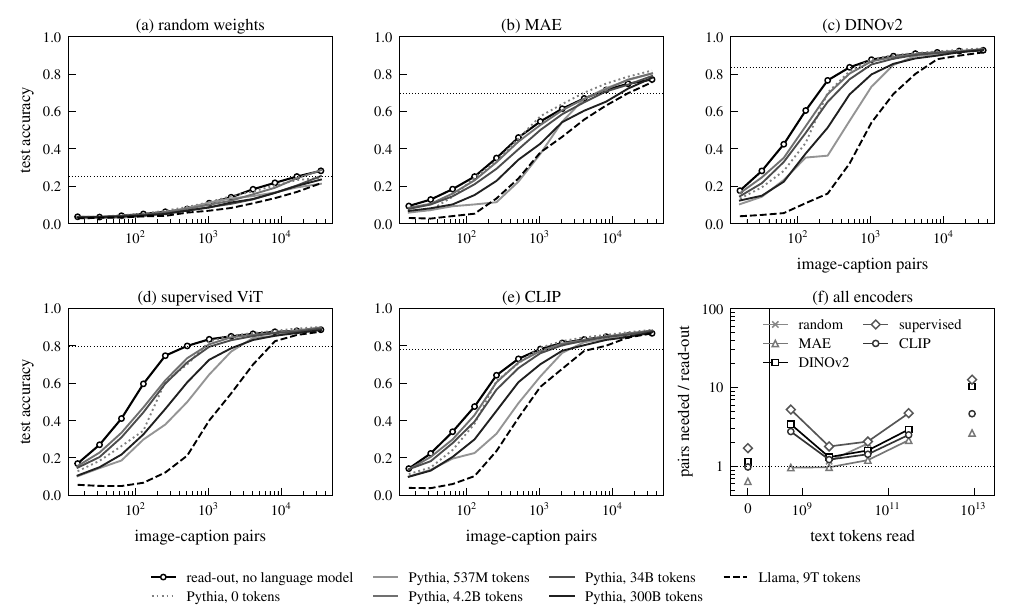}
		\caption{Experiment 6. (a) to (e) Test accuracy against the number of pairs for each vision encoder, as a mean over three seeds. The dotted line is the target of the encoder. (f) Pairs needed with each language model divided by the pairs needed by the read-out, against the text read by the language model. A learner that does not reach the target has no point.}
		\label{fig-real}
	\end{figure}

	Training sets contain 16 to 16384 pairs in powers of two. Another set contains all 35000 pairs, and each smaller set is part of every larger one. Training uses Adam with a batch size of 128, a 20-step warm-up, and a learning rate of $10^{-3}$. The training loss is averaged over windows, each of one pass through all pairs, or of 50 steps when a pass is shorter. After five windows where the average loss improves by at most 0.1 percent, the learning rate is divided by ten. After the learning rate reaches $10^{-6}$, five more such windows end the run. All runs have no limit on steps or time, and they took 1050 to 138644 steps. $n^\star$ is the number of pairs at which the test accuracy first reaches the target, obtained by linear interpolation over the logarithm of the training set size, then the median over three seeds. \Cref{tab-real,tab-real-fixed} give $n^\star$ for each learner, encoder, and target, and \cref{fig-real} gives the accuracy for each size.
	
	We compare these learners on each encoder's own target and on the three fixed accuracies, obtaining 17 encoder-target combinations that at least one learner reaches. In each combination, the learner requiring the fewest pairs has read no text, and it is the read-out in 13 and the untrained Pythia in 4. At each trained encoder's own target, the checkpoints with text require 1.05 to 3.3 times as many pairs as the untrained Pythia. Over these four checkpoints, the slope of $\log n^\star$ against the logarithm of the tokens read is $0.12\pm0.04$ with MAE, and within one standard error of zero with the other three trained encoders. At the fixed accuracies, in the 18 cases using DINOv2, the supervised encoder, and CLIP, the middle two checkpoints require fewer pairs than the untrained Pythia in 14, down to 0.61 times as many, but more than the read-out in all 18. Llama's fit to the training pairs is worse than that of the other learners. With a trained encoder, its training accuracy drops as low as 0.82, while the read-out and each Pythia checkpoint remain above 0.95. Therefore, some of the extra pairs it needs are due to optimization.
	\begin{table}[h]
		\caption{Experiment 6. Top, the target accuracy of each encoder. Middle, the pairs needed to reach it, as a median over three seeds. A dash means that no seed reaches the target with all 35000 pairs, and $\dagger$ that two of the three seeds reach it. Bottom, the test accuracy with all 35000 pairs.}
		\label{tab-real}
		\begin{center}
			\begin{small}
				\begin{tabular}{llccccc}
					\toprule
					Learner & Tokens read & Random & MAE & DINOv2 & Supervised & CLIP \\
					\midrule
					Target accuracy & & 0.254 & 0.694 & 0.835 & 0.798 & 0.780 \\
					\midrule
					Read-out & -- & 17308 & 5850 & 541 & 516 & 957 \\
					Pythia & $0$ & -- & 3777 & 620 & 879 & 941 \\
					Pythia & $5.4\times10^{8}$ & -- & 5645 & 1853 & 2707 & 2649 \\
					Pythia & $4.2\times10^{9}$ & 20159 & 5704 & 709 & 923 & 1167 \\
					Pythia & $3.4\times10^{10}$ & 33756$^\dagger$ & 7023 & 862 & 1066 & 1364 \\
					Pythia & $3.0\times10^{11}$ & -- & 12569 & 1590 & 2438 & 2404 \\
					Llama & $9\times10^{12}$ & -- & 15462 & 5563 & 6478 & 4457 \\
					\midrule
					Read-out & -- & 0.282 & 0.771 & 0.928 & 0.886 & 0.867 \\
					Pythia & $0$ & 0.244 & 0.819 & 0.938 & 0.901 & 0.885 \\
					Pythia & $5.4\times10^{8}$ & 0.213 & 0.804 & 0.934 & 0.893 & 0.880 \\
					Pythia & $4.2\times10^{9}$ & 0.286 & 0.804 & 0.934 & 0.898 & 0.882 \\
					Pythia & $3.4\times10^{10}$ & 0.255 & 0.790 & 0.932 & 0.893 & 0.880 \\
					Pythia & $3.0\times10^{11}$ & 0.235 & 0.780 & 0.928 & 0.884 & 0.873 \\
					Llama & $9\times10^{12}$ & 0.216 & 0.757 & 0.916 & 0.876 & 0.866 \\
					\bottomrule
				\end{tabular}
			\end{small}
		\end{center}
	\end{table}
	
	\begin{table}[h]
		\caption{Experiment 6, pairs needed for a test accuracy of 30, 50 and 70 percent, as a median over three seeds. With random weights no learner reaches 30 percent.}
		\label{tab-real-fixed}
		\begin{center}
			\begin{small}
				\setlength{\tabcolsep}{4pt}
				\begin{tabular}{llcccccccccccc}
					\toprule
					& & \multicolumn{3}{c}{MAE} & \multicolumn{3}{c}{DINOv2} & \multicolumn{3}{c}{Supervised} & \multicolumn{3}{c}{CLIP} \\
					Learner & Tokens read & 30 & 50 & 70 & 30 & 50 & 70 & 30 & 50 & 70 & 30 & 50 & 70 \\
					\midrule
					Read-out & -- & 180 & 700 & 6372 & 36 & 95 & 199 & 40 & 98 & 209 & 58 & 144 & 403 \\
					Pythia & $0$ & 196 & 674 & 4122 & 69 & 166 & 253 & 88 & 201 & 538 & 81 & 177 & 482 \\
					Pythia & $5.4\times10^{8}$ & 755 & 1722 & 6078 & 94 & 507 & 903 & 137 & 454 & 1445 & 228 & 623 & 1478 \\
					Pythia & $4.2\times10^{9}$ & 215 & 811 & 6213 & 47 & 126 & 263 & 54 & 157 & 415 & 66 & 167 & 470 \\
					Pythia & $3.4\times10^{10}$ & 273 & 1033 & 7553 & 57 & 142 & 315 & 65 & 167 & 453 & 75 & 184 & 608 \\
					Pythia & $3.0\times10^{11}$ & 388 & 1532 & 13226 & 90 & 245 & 559 & 108 & 287 & 878 & 124 & 306 & 1011 \\
					Llama & $9\times10^{12}$ & 709 & 2701 & 16384 & 487 & 875 & 2026 & 689 & 1624 & 3601 & 341 & 725 & 2624 \\
					\bottomrule
				\end{tabular}
			\end{small}
		\end{center}
	\end{table}
	
\end{document}